\documentclass[10pt,twocolumn,letterpaper]{article}

\usepackage[pagenumbers]{cvpr}   

\usepackage{times}
\usepackage{epsfig}
\usepackage{graphicx}
\usepackage{amsmath}
\usepackage{amssymb}

\usepackage{booktabs}       
\usepackage{multirow}       
\usepackage{array}          
\usepackage{placeins}       
\usepackage{xcolor}         
\usepackage{microtype}      
\usepackage{subcaption}     

\usepackage[pagebackref=true,breaklinks=true,letterpaper=true,
            colorlinks,urlcolor=blue!60!black,bookmarks=false]{hyperref}
\makeatletter\g@addto@macro\UrlBreaks{\do\-}\makeatother

\newcommand{\bpcer}{\ensuremath{\mathrm{BPCER}}}
\newcommand{\apcer}{\ensuremath{\mathrm{APCER}}}
\newcommand{\acer}{\ensuremath{\mathrm{ACER}}}

\newcommand{\iou}{\ensuremath{\mathrm{IoU}}}

\usepackage{dblfloatfix}    
\title{How Trustworthy Are Partial Spoof Detectors?\\
A Cross-Domain Operational Audit for Speaker Recognition}

\author{Yash Sukhdeve$^{*}$ \quad Ajan Ahmed \quad Masudul H. Imtiaz\\[3pt]
{\small Department of Electrical and Computer Engineering}\\
{\small Clarkson University, Potsdam, NY 13699, USA}\\[2pt]
{\hypersetup{urlcolor=black}\tt\small \href{mailto:sukhdeya@clarkson.edu}{sukhdeya@clarkson.edu}\quad
\href{mailto:aahmed@clarkson.edu}{aahmed@clarkson.edu}\quad
\href{mailto:mimtiaz@clarkson.edu}{mimtiaz@clarkson.edu}}\\[2pt]
{\small $^{*}$Corresponding author: Yash Sukhdeve}
}

\begin{document}

\AddToShipoutPicture*{\AtPageLowerLeft{%
  \put(3,113.604){\rotatebox{90}{%
    \fontsize{12bp}{14.4bp}\selectfont\bfseries
    Accepted at \textit{IEEE/IAPR} International Joint Conference on Biometrics (IJCB), 2026%
  }}%
}}

\maketitle
\thispagestyle{plain}

\begin{abstract}

Partial spoof detection is harder than full-utterance detection because only a small part of the signal is manipulated. At the same time, the rest stays bonafide, so a detector needs to decide both whether an utterance is manipulated and where it happens. Existing systems do well on PartialSpoof, but newer datasets use more realistic attacks (LLM-guided word replacement, modern multilingual TTS, neural speech editing), so it is unclear whether cues learned from older attacks still transfer or whether different architectures fail in different ways. We audit three representative localization detectors, MRM, BAM, and CFPRF, across PartialSpoof, LlamaPartialSpoof, PartialEdit, and the English subset of HQ-MPSD, with thresholds calibrated in-domain and applied without target-domain recalibration. Detectors that perform well on PartialSpoof degrade sharply once the attack distribution changes. BAM and MRM fall below 1~\% utterance-level EER on PartialSpoof, but on LlamaPartialSpoof, utterance-level EER reaches 12.26 - 27.65~\% and segment-level EER 24.52 - 43.82~\%, and PartialEdit pushes segment-level EER to 32.71 - 45.15~\%. Majority-vote fusion does not recover performance because the detectors fail on the same utterances, and per-utterance IoU shows that a detector can flag an utterance while still missing the manipulated region. PartialSpoof-trained cues therefore transfer unevenly, and the audit protocol used here offers a practical way to test detector generalization before deployment.

\end{abstract}

\section{Introduction}
\label{sec:intro}

%

Audio deepfakes pose a growing threat to speaker verification, forensic
analysis, and media authenticity.
The existing spoof detection literature ~\cite{babu2022xls,baevski2020wav2vec,chen2022wavlm,li2024survey} has focused on fully
synthesized or fully converted utterances generated with text-to-speech
(TTS) or voice conversion (VC), as well as more recent neural speech
editing attacks.
Even in this setting, generalization remains difficult: a model trained
on one dataset or attack type, may learn dataset-specific artifacts (e.g., recording-channel, resampling, or normalization artifacts)
rather than attack-invariant cues, leading to degraded performance under
unseen synthesis methods, recording conditions, or data
distributions~\cite{muller2024harder,li2024survey}. Partial spoofing presents an additional challenge.
Only a small portion of the utterance is manipulated while the remaining portion
stays bonafide, so replacing a few words can change the meaning of the
whole recording while most of the signal remains authentic.
This makes partial spoof detection harder than full-utterance detection.
A system must decide not only whether an utterance contains
manipulation, but also find where the manipulated region lies.
As neural speech editing and splicing methods improve, manipulated
segments may leave fewer perceptible artifacts or visually obvious
discontinuities in the spectrogram.
Detectors, therefore, need to rely on robust acoustic evidence rather than
only on simple boundary or splicing cues.

Several datasets have been introduced to study this problem.
PartialSpoof~\cite{zhang2023partialspoof}, among the earliest widely
used benchmarks, was built from ASVspoof 2019 by substituting short
synthesized segments into genuine recordings.
More recent datasets make the manipulation more realistic and harder to
detect: LlamaPartialSpoof~\cite{luong2025llamaps} uses a large language
model (LLM) to choose replacement words and forced alignment to insert
modern TTS segments while reducing obvious temporal seams, whereas
PartialEdit~\cite{zhang2025partialedit} regenerates words in place with
neural speech editing rather than conventional splicing.
HQ-MPSD~\cite{li2025hqmpsd} further extends this setting with
high-quality multilingual partial spoofing based on recent TTS systems. These datasets mark a shift from controlled splice-based
benchmarks toward more diverse and realistic attack distributions.

This evolution raises a practical question: do detectors that perform
well on PartialSpoof remain reliable on newer partial spoof datasets?
Existing methods contribute strong localization architectures, including
multi-resolution supervision~\cite{zhang2023partialspoof}, boundary-aware
attention~\cite{zhong2024bam}, and coarse-to-fine proposal
refinement~\cite{wu2024cfprf}.
Strong in-domain performance, however, need not imply cross-domain
reliability once the generation process, data distribution, and boundary
artifacts change.
It is also unclear whether such architectural diversity yields
complementary errors, or whether different detectors fail on the same
utterances under domain shift.

This study performs an operational audit and evaluate three publicly available and representative detectors, MRM,
BAM, and CFPRF, which instantiate the three paradigms above, across
PartialSpoof, LlamaPartialSpoof, PartialEdit, and the English subset of
HQ-MPSD.
Detection thresholds are calibrated in-domain and then applied without
target-domain recalibration (Section~\ref{sec:protocol}), so the
evaluation reflects deployment on attacks that differ from a detector's
training distribution.
Our contributions are:

\begin{enumerate}
  \item \textbf{Joint cross-domain audit.}
        We evaluate individual detectors and
        majority-vote fusion across newer partial spoof datasets.

  \item \textbf{Correlated failure analysis.}
        We examine whether detectors with different
        front-ends and localization mechanisms make complementary or
        shared errors under domain shift.

  \item \textbf{Detection versus localization analysis.}
        We use per-utterance ($\iou$) distributions to distinguish utterance-level detection from temporal localization reliability.
\end{enumerate}

Section~\ref{sec:related} reviews related work;
Sections~\ref{sec:datasets}--\ref{sec:models} describe the datasets
and experimental setup;
Sections~\ref{sec:results} and~\ref{sec:analysis} present results
and mechanistic analysis;
Section~\ref{sec:conclusion} concludes.

\section{Related Work}
\label{sec:related}

%

Speech anti-spoofing is fundamentally an operational problem: a countermeasure
is useful only if it stays reliable when the synthesis pipeline, recording
conditions, or attack type, differ from those seen in training. Surveys in this
field report rapid progress on in-domain benchmarks while identifying
cross-dataset generalization as a persistent open
challenge~\cite{li2024survey}. This caution is well-founded. M\"{u}ller
\etal~\cite{muller2024harder} decompose the gap between in-domain and
out-of-domain performance into a \emph{hardness} component (attacks becoming
intrinsically harder) and a \emph{difference} component (distributions
diverging), and find the hardness term practically negligible, so that
out-of-domain failure is driven primarily by distribution shift rather than by
stronger attacks. The lesson bears acutely on partial spoofing, where only a
short region of an otherwise genuine utterance is manipulated, and where
threshold stability, false-alarm behavior, and localization quality all affect
deployment value.

Partial spoofing emerged as a distinct threat model when early work showed that
countermeasures trained on fully synthesized utterances degrade sharply on
utterances containing only short manipulated regions. Zhang
\etal~\cite{zhang2021initial} first formulated the task and released an initial
database with joint utterance-level and segment-level labels, and Yi
\etal~\cite{yi2021halftruth} independently introduced Half-Truth, in which selected words of a genuine recording are replaced by synthesized speech. The
extended PartialSpoof dataset~\cite{zhang2023partialspoof} subsequently became
the canonical benchmark, pairing utterance-level detection with
multi-resolution segment-level localization. More recent datasets progressively
remove the easy splice artifacts of these early datasets or widen the attack
surface: LlamaPartialSpoof~\cite{luong2025llamaps} uses a large language model
to drive semantically coherent text-to-speech insertions,
PartialEdit~\cite{zhang2025partialedit} applies seamless neural speech editing
that leaves no boundary discontinuity, HQ-MPSD~\cite{li2025hqmpsd} controls
synthesis artifacts to expose detectors that depend on them, and
MIST~\cite{vu2026mist} extends the setting to multiple inpainted regions per
utterance. Partial spoof
detection is therefore no longer a single benchmark but a family of
increasingly realistic attack settings.

Detector design has diversified in parallel, with methods differing less in
their classification objective than in the cue they assume carries forensic
evidence. The multi-resolution model was released with
PartialSpoof~\cite{zhang2023partialspoof} supervises predictions jointly at
frame, segment, and utterance scales to enforce cross-scale consistency.
CFPRF~\cite{wu2024cfprf} casts localization as coarse proposal generation
followed by refinement, adapted from temporal action localization.
BAM~\cite{zhong2024bam} concentrates on the transition between genuine and
synthesized regions through boundary-aware attention. More recent work
questions the boundary assumption: SAL~\cite{mao2026sal} argues that effective
localization must model segment interiors rather than rely on transition
artifacts, and Split and Conquer~\cite{rimon2026splitconquer} decomposes the
problem into boundary detection followed by independent segment classification.
For a literature review, the salient point is not the particular speech encoder a
method adopted, but the differing hypotheses each embodies about where the
evidence of manipulation lies. This diversity raises an evaluation question: the
architectures cannot answer themselves: do detectors built on different
assumptions fail independently enough to provide complementary robustness
outside the training distribution?

Evaluation methodology has evolved alongside detector design. Partial spoof
studies report utterance-level and segment-level EER, but localization research
has repeatedly argued that a single scalar score is insufficient. Zhang and
Sim~\cite{zhang2022iou} evaluate fake-segment localization with
intersection-over-union, and Range-EER~\cite{zhang2023rangeer} replaces
point-based scoring with a boundary-position-tolerant measure, both of which are motivated by
the observation that pointwise EER over-relies on a chosen temporal resolution.
The most directly related study, Luong \etal~\cite{luong2025robust}, evaluates
partial spoof localizers out-of-domain and shows that EER thresholds calibrated
in-domain transfer poorly, cautioning that threshold-free metrics can obscure
deployment readiness. 

Across this literature, a consistent picture emerges. Partial spoofing is a distinct and
practically important threat model; specialised detectors report strong
in-domain scores; and newer datasets and cross-domain analyses indicate that
those scores may not survive once artifacts change or become acoustically
seamless~\cite{muller2024harder,zhang2025partialedit,li2025hqmpsd}. What remains
largely unexamined is a detector-centered operational audit: whether multiple
published partial spoof detectors, compared under a single fixed threshold
protocol across qualitatively different unseen attack families, stay
trustworthy; whether fusing architecturally distinct detectors actually buys
robustness or merely combines correlated errors; and whether utterance-level
detection success and temporal localization quality come apart under the domain
shift~\cite{luong2025robust}. To the best of our knowledge, this combination has
not been studied. Hence, this paper presents an audit of how trustworthy current partial spoof detectors are under the domain
shift.

\section{Datasets}
\label{sec:datasets}

%

\begin{table}[t]
  \centering
  \caption{Evaluation datasets.\\}

  \label{tab:datasets}
  \small
  \setlength{\tabcolsep}{1pt}
  \begin{tabular}{llll
>{\raggedleft\arraybackslash}p{1.9cm}}
    \toprule
    Dataset & Total & Spoof & Genuine & Role \\
    \midrule
    PartialSpoof~\cite{zhang2023partialspoof} & 71{,}237 & 63{,}882 & 7{,}355
      & In-domain (train \& threshold source) \\
    LlamaPS~\cite{luong2025llamaps}           & 140{,}607 & 130{,}034 & 10{,}573
      & Cross-domain: LLM-driven TTS \\
    PartialEdit~\cite{zhang2025partialedit}   & 88{,}330 & 88{,}330 & 0
      & Cross-domain: neural speech editing \\
    HQ-MPSD~\cite{li2025hqmpsd}              & 21{,}588 & 15{,}487 & 6{,}101
      & Cross-domain: TTS (English subset) \\
    \bottomrule
  \end{tabular}
\end{table}

The four datasets in the table(Table~\ref{tab:datasets}), each representing a qualitatively distinct
attack surface. This design separates in-domain performance from cross-domain robustness, allowing failures in each setting to be studied independently.

\textbf{PartialSpoof}~\cite{zhang2023partialspoof} is the in-domain
baseline.
The evaluation partition contains 71,237 utterances (63,882 spoofed;
7,355 bonafide), constructed by splicing synthesized and converted speech segments from
the ASVspoof~2019 LA source dataset~\cite{wang2020asvspoof} into bonafide
recordings at sentence boundaries.
All three detectors were trained on this dataset and their detection
thresholds were calibrated using this domain.
Strong performance on PartialSpoof is expected; the question this paper
asks is whether that performance transfers.

\textbf{LlamaPartialSpoof} (LlamaPS)~\cite{luong2025llamaps} stresses the same
task with a harder attack. An LLM selects replacement words, modern TTS generates semantically coherent insertions, and forced-alignment post-processing reduces obvious boundary discontinuities. LlamaPS therefore probes whether detectors trained on PartialSpoof generalise to more natural insertions where splice cues are weaker. The released test partition contains 140{,}616 utterances: 96{,}582 partial spoofs, 33{,}461 fully synthesized attacks, and 10{,}573 bonafide utterances. Since this study targets partial spoof detection, we exclude the fully synthesized attacks. We also remove nine utterances below MRM's minimum-length constraint, leaving a common scored subset of 96{,}573 partial spoofs and 10{,}573 bonafide utterances. (Section~\ref{sec:protocol}).

\textbf{PartialEdit}~\cite{zhang2025partialedit} targets a different
failure mode. Neural speech editing regenerates a selected word in place while conditioning on the surrounding speech. As a result, the edited region does not expose the same splice-boundary cues that detectors may learn from PartialSpoof. We use the E1 and E2 editing subsets (not the codec-resynthesized variants); the 88,330 edited utterances contain no bonafide class, so
utterance-level EER is undefined, and we report segment-level and
frame-level metrics only.
This dataset probes whether temporal localization survives when the manipulation is acoustically continous rather than marked by a boundary artifact.

\textbf{HQ-MPSD}~\cite{li2025hqmpsd} is a multilingual dataset with
controlled synthesis artifacts at varying severity levels.
We evaluate on the English-only subset (21,588 utterances) to
isolate cross-domain TTS generalization from cross-lingual transfer,
keeping the test held constant in language across the three
cross-domain datasets.
Frame-level ground-truth annotations are not publicly available, so we
report utterance-level detection only.
Its 15,487 spoof utterances comprise 9,384 partial spoofs and 6,103 fully
synthesized utterances; as for LlamaPS, we evaluate on the partial-spoof
subset (Section~\ref{sec:protocol}). Bonafide utterances number 6,101.

\section{Methodology}
\label{sec:models}

%

\subsection{Detectors}

This study performs an audit on three open-source partial spoof detectors representing distinct
back-end. (Table~\ref{tab:models}); more recent localizers such as
SAL~\cite{mao2026sal} and Split and Conquer~\cite{rimon2026splitconquer} have
no public checkpoints at the time of writing and are not audited.
All three use a transformer-based self-supervised speech encoder as their
front-end, producing frame-level representations before passing them to detector-specific back ends.

\textbf{BAM}~\cite{zhong2024bam} uses WavLM Large~\cite{chen2022wavlm} as
its front-end and adds a boundary-aware attention mechanism that explicitly
models the acoustic transition between genuine and synthesised segments.
Frame predictions are pooled to 160\,ms resolution (8 frames per segment).
BAM's inductive bias is that genuine-to-spoof transitions have a distinctive
acoustic signature independent of the interior properties of either segment.

\textbf{CFPRF}~\cite{wu2024cfprf} uses XLS-R 300M~\cite{babu2022xls} and
adopts a two-stage proposal-refinement paradigm adapted from temporal action
localization.
A frame detection network (FDN) generates coarse candidate spoof intervals
from frame-level scores; a proposal refinement network (PRN) re-examines each
interval in context to adjust its boundaries.
CFPRF operates at 20\,ms resolution.

\textbf{MRM}~\cite{zhang2023partialspoof} uses wav2vec~2.0
Large~\cite{baevski2020wav2vec} and simultaneously optimises losses at three
temporal scales: per-frame (20\,ms), per-segment (contiguous same-label run),
and per-utterance.
Multi-resolution training aims to produce representations that are consistent
across temporal scales.

\begin{table}[t]
\small
  \centering
  \captionsetup{skip=9pt} 
  \caption{Detector architecture summary.
           Res.\ = temporal resolution of frame-level output.\\}
  \label{tab:models}
  \setlength{\tabcolsep}{1pt}
  \begin{tabular}{rrrr}
    \toprule
    Detector & Front-end & Back-end & Res. \\
    \midrule
    BAM   & WavLM Large       & Boundary attention    & 160\,ms \\
    CFPRF & XLS-R 300M        & Proposal refinement   & \phantom{0}20\,ms \\
    MRM   & wav2vec~2.0 Large & Multi-resolution loss & \phantom{0}20\,ms \\
    \bottomrule
  \end{tabular}
\end{table}

Decision thresholds at the in-domain EER operating point are: BAM 0.99, CFPRF 0.71, and MRM 0.92.
Each detector is evaluated using the authors' publicly released checkpoint, so the audit targets the published models rather than independent reimplementations. As a reproduction check, our in-domain CFPRF segment-level EER is 7.70~\%, close to the 7.61~\% reported by Luong \etal~\cite{luong2025robust}. Our MRM utterance-level EER is 0.94~\%, and our BAM 160{ms} segment-level EER is 4.65~\%, within about one percentage point of the 0.49~\% and 3.58~\% reported by Zhang \etal~\cite{zhang2023partialspoof} and Zhong \etal~\cite{zhong2024bam}. These small reproduction gaps are much smaller than the cross-domain degradation reported later, so the audit conclusions are not driven by reproduction error.

\noindent\textbf{Architectural diversity and shared failure risk.}
The three detectors differ in front-end pre-training objective, in back-end architecture, and in training
loss.
Yet all three front-ends are pre-trained on natural
speech without spoof examples.
It is hypotheszised that attacks producing phonetically natural audio will
defeat all three front-ends simultaneously, regardless of back-end differences,
so their errors should correlate under domain shift.
Section~\ref{sec:analysis} tests this hypothesis and refines it: the three
front-ends differ, so the correlation observed most plausibly reflects a
shared training distribution.

%

\subsection{Evaluation Metrics}
\label{sec:metrics}

\textbf{Detection.}
This study reports Equal Error Rate (EER) at two granularities.
Utterance-level EER (Utt-EER) treats each utterance as a single
binary classification instance and is the standard metric for full-utterance
spoofing countermeasures.
Segment-level EER (Seg-EER) operates on the frame-level score
sequence: each 20\,ms frame is classified independently and EER is computed
over all frames.
BAM's 160\,ms pooling is accounted for by replicating the segment score
across the constituent frames.

For ensemble evaluation and deployment-oriented analysis, the ISO/IEC~30107-3~\cite{iso30107_3} metrics are also reported.
Attack Presentation Classification Error Rate (APCER, the fraction
of spoof utterances accepted as bonafide),
Bonafide Presentation Classification Error Rate (BPCER, the fraction
of bona fide utterances rejected as spoof), and
Average Classification Error Rate (ACER~$= (\text{APCER} +
\text{BPCER})/2$).
It preferred not to report accuracy as a primary metric because the spoof-to-bona fide
ratio varies across datasets and accuracy is not informative under class imbalance.

\textbf{localization.}
For each utterance the frame-level Intersection over Union between
the ground-truth spoof segment mask $G$ and the detector's predicted mask $P$ is computed:
\begin{equation}
  \text{IoU} = \frac{|P \cap G|}{|P \cup G|},
  \label{eq:iou}
\end{equation}
with the convention that $\text{IoU} = 1$ when both $P$ and $G$ are empty
(a bona fide utterance correctly predicted as bona fide).
Rather than reporting mean IoU as a scalar, the full per-utterance
IoU distribution~\cite{zhang2022iou} has been reported, including the fraction of utterances
with $\text{IoU} = 0$ (complete localization failure) and the fraction with
$\text{IoU} \geq 0.7$ (high-quality localization).
The distribution separates two failure types that a scalar cannot: a detector may
achieve an acceptable EER while placing the predicted spoof region in the
wrong part of the utterance.

\textbf{Statistical precision.}
Evaluation sets contain between 21{,}588 and 140{,}607 utterances, so the
sampling error on every reported rate is at most about one percentage point
(95\% Wilson and normal-approximation intervals).
Therefore, the point estimates are reported, and the reserve inferential testing for the
paired detector comparisons (McNemar's exact test,
Section~\ref{sec:results:crossdomain}), where the relevant question is whether
two systems differ rather than the precision of a single rate.

\subsection{Evaluation Protocol}
\label{sec:protocol}

\textbf{Partial-spoof evaluation.}
The spoof composition of all four datasets is as follows.
PartialSpoof and PartialEdit are effectively partial-only (4 and 28 fully
synthesized utterances, under 0.1\%) and are used as released.
LlamaPS and HQ-MPSD include sizeable fully-synthesized subsets (25.7\% and
39.4\% of their spoof class). Because this study concerns partial spoof, those utterances are excluded, and the partial-spoof subset is reported.
The fully-synthesized utterances yield higher EER for all three detectors
than the partial spoofs (for example BAM 27.0\% versus 12.3\% on LlamaPS),
consistent with the detectors' reliance on genuine-to-spoof
transitions~\cite{liu2024howdo}, so the partial-only scores are lower than
the mixed-set scores.

\textbf{Fixed thresholds.}
All detection thresholds are fixed at the in-domain EER operating
point calibrated on the PartialSpoof evaluation partition and applied
unchanged to every cross-domain dataset; no separate development split is
reserved, so the in-domain operating point is a best case that only
sharpens the cross-domain contrast.
This reflects a realistic deployment scenario: a system is calibrated
once on available labelled data and deployed without re-tuning when
the input distribution changes.

\textbf{Two IoU conditions.}
The localization metric is evaluated under two conditions.
Let $U$ denote the set of test utterances and
$U_{\mathrm{spoof}} \subseteq U$ the spoof-labelled subset.
For detector $d$, $P_d^{\mathrm{utt}}(u)$ is the predicted spoof mask when
the utterance is classified spoof at the utt-EER threshold and
$\emptyset$ otherwise;
$P_d^{\mathrm{frame}}(u)$ is the mask obtained by thresholding the
per-frame score at the frame-EER threshold.
The dataset-level means under each condition are then:
\begin{align}
  \mathrm{IoU}^{\mathrm{op}}_d  &= \tfrac{1}{|U|} \!\!\sum_{u \in U} \mathrm{IoU}\bigl(P_d^{\mathrm{utt}}(u),\, G(u)\bigr),
   \label{eq:iou_op} \\
  \mathrm{IoU}^{\mathrm{loc}}_d &= \tfrac{1}{|U_{\mathrm{spoof}}|} \!\!\!\!\sum_{u \in U_{\mathrm{spoof}}}\!\!\! \mathrm{IoU}\bigl(P_d^{\mathrm{frame}}(u),\, G(u)\bigr).
   \label{eq:iou_loc}
\end{align}
$\mathrm{IoU}^{\mathrm{op}}$ operational) penalises false alarms
on bonafide speech and rewards correct bonafide rejection;
$\mathrm{IoU}^{\mathrm{loc}}$ localization-conditional) isolates
the localizer from the decision boundary.

\textbf{FAR-constrained operating point.}
To complement EER-based analysis, we evaluate each detector at a
fixed false acceptance rate of FAR~$= 1\%$, corresponding to the
99th percentile of in-domain bonafide scores.
The resulting \bpcer\ quantifies how severely each detector flags bonafide
utterances when constrained to miss at most 1\% of spoof in-domain,
indicating the operational cost of deployment under distribution shift.

\section{Results}
\label{sec:results}

%

\subsection{In-Domain Baseline}
\label{sec:results:indomain}

On PartialSpoof, all three detectors reach low utterance-level EER
(Table~\ref{tab:detection}): BAM achieves 0.54\%, MRM 0.94\%, and
CFPRF 5.88\%.
Majority-vote fusion reduces \bpcer\ to 0.4\% and \apcer\ to 0.8\%,
indicating that the detectors are reliable under matched in-domain conditions. This in-domain performance is the reference point for the cross-domain audit.

\begin{table}[t]
\small
  \centering
  \caption{Utterance-level EER (\%) across datasets. 
           (Section~\ref{sec:protocol}).
           PartialEdit EER is undefined (no bonafide class)Lower is better.
           \\}
           
  \label{tab:detection}
  \setlength{\tabcolsep}{5pt}
  \begin{tabular}{rrrr}
    \toprule
    Detector & PartialSpoof & LlamaPS & HQ-MPSD \\
    \midrule
    BAM   & \phantom{0}0.54 & 12.26 & \phantom{0}8.25 \\
    CFPRF & \phantom{0}5.88 & 27.65 & 12.52 \\
    MRM   & \phantom{0}0.94 & 24.76 & 10.31 \\
    \bottomrule
  \end{tabular}
\end{table}

\subsection{Cross-Domain Degradation}
\label{sec:results:crossdomain}

Cross-domain performance drops sharply on LlamaPartialSpoof. Utterance-level EER rises
to 12.26\% (BAM), 24.76\% (MRM), and 27.65\% (CFPRF)
(Table~\ref{tab:detection}).
Even the best detector degrades by more than a factor
of twenty (0.54\% to 12.26\%).
On HQ-MPSD, degradation is less severe but still substantial:
8.25\%, 10.31\%, and 12.52\% respectively.
Pairwise McNemar's exact tests show every detector pair differs
significantly on every dataset (raw $p < 10^{-7}$.
The direction of disagreement also changes across domains:
on BAM - CFPRF, BAM is correct on 96\% of the discordant utterances
in-domain but only 53\% on LlamaPartialSpoof and 81\% on HQ-MPSD.
The best detector is dataset-dependent.
The degradation also appears at the segment level (Table~\ref{tab:segment}). On
LlamaPartialSpoof, Seg-EER rises to 24.52\% (BAM), 42.97\% (CFPRF), and
43.82\% (MRM), approaching the 50\% chance level for the two 20\,ms
detectors.
PartialEdit contains no bona fide utterances, so utterance-level EER is
undefined~(Section~\ref{sec:datasets}); at the segment level BAM and MRM
are near chance (Seg-EER 45.15\% and 44.07\%).
CFPRF is the exception that defines the dissociation: its frame scores
carry a genuine discriminative signal, with a threshold ROC-AUC of 0.721, yet its Seg-EER of 32.71\% shows
that this signal cannot be turned into a reliable localization decision.

\begin{table}[tb]
\small
  \centering
  \caption{Segment-level performance.
           Seg-EER: equal error rate at the frame level (random chance = 50\%).
           Seg-F1: at Seg-EER threshold.
           \\}
  \label{tab:segment}
  \setlength{\tabcolsep}{3pt}
  \begin{tabular}{rrrrr}
    \toprule
    Dataset & Metric & BAM & CFPRF & MRM \\
    \midrule
    PartialSpoof & Seg-EER (\%) & 4.65 & 7.70 & 13.91 \\
                 & Seg-F1      & 0.796 & 0.896 & 0.818 \\
    \midrule
    LlamaPS      & Seg-EER (\%) & 24.52 & 42.97 & 43.82 \\
                 & Seg-F1      & 0.701 & 0.566 & 0.558 \\
    \midrule
    PartialEdit  & Seg-EER (\%) & 45.15 & 32.71 & 44.07 \\
                 & Seg-F1      & 0.314 & 0.435 & 0.322 \\
    \bottomrule
  \end{tabular}
\end{table}

\subsection{Ensemble Does Not Recover Generalization}
\label{sec:results:ensemble}

Majority-vote fusion achieves \bpcer~$= 0.4\%$ in-domain,
degrades to \bpcer~$= 68.7\%$ on LlamaPartialSpoof.
The aggregate \acer\ rises from 0.6\% to 34.4\%.
The ensemble does not outperform the best single detector. Architectural diversity does not translate to complementary cross-domain coverage.
This failure is not specific to majority voting.
On LlamaPartialSpoof, soft-voting over in-domain-normalized scores gives an ensemble EER of 13.55\%, which is not better than the best single detector (12.26\%);
OR and AND fusion trade false alarms against misses
but leaves \acer\ at 46.8\% and 10.2\%, respectively.
None of the tested fusion rule restores the in-domain reliability level on these datasets.

The result also persists away from the equal-error operating point. At a strict FAR~$=1~\%$ threshold fixed on PartialSpoof and applied unchanged across domains, the ensemble still rejects 62.0~\% of bonafide LlamaPartialSpoof utterances and 25.4~\% on HQ-MPSD (Table~\ref{tab:far}). In-domain calibration therefore does not provide a transferable operating guarantee.

\begin{table}[t]
\small
  \centering
  \caption{Bonafide rejection (\bpcer, \%) at thresholds fixed on PartialSpoof and applied unchanged across domains
           (Section~\ref{sec:protocol}).EER denotes the equal-error operating point; FAR denotes the strict FAR~$=1\%$ operating point. \\}
  \label{tab:far}
  \setlength{\tabcolsep}{3pt}
  \begin{tabular}{r rr rr rr}
    \toprule
              & \multicolumn{2}{c}{PartialSpoof} & \multicolumn{2}{c}{LlamaPS} & \multicolumn{2}{c}{HQ-MPSD} \\
    \cmidrule(lr){2-3}\cmidrule(lr){4-5}\cmidrule(lr){6-7}
    Detector  & EER & FAR & EER & FAR & EER & FAR \\
    \midrule
    BAM       & \phantom{0}0.53 & 1.01 & 19.67 & 28.71 & 13.33 & 18.73 \\
    CFPRF     & \phantom{0}5.86 & 1.01 & 69.62 & 53.37 & 43.78 & 25.96 \\
    MRM       & \phantom{0}0.94 & 1.01 & 87.77 & 88.95 & 39.31 & 41.08 \\
    \midrule
    Majority  & \phantom{0}0.38 & 0.33 & 68.70 & 62.02 & 29.98 & 25.36 \\
    \bottomrule
  \end{tabular}
\end{table}


\subsection{localization Performance}
\label{sec:results:localization}

\begin{table*}[t]
  \centering
  \caption{Mean per-utterance IoU under the two evaluation conditions of Section~\ref{sec:protocol}:
           operational (eq.~\ref{eq:iou_op}, all utterances at utt-EER threshold) and
           localization-conditional (eq.~\ref{eq:iou_loc}, spoof-only at frame-EER threshold).
           \\}

  \label{tab:iou}
  \small
  \setlength{\tabcolsep}{4pt}
  \begin{tabular}{r rrr rrr rrr}
    \toprule
                              & \multicolumn{3}{c}{PartialSpoof} & \multicolumn{3}{c}{LlamaPS} & \multicolumn{3}{c}{PartialEdit} \\
    \cmidrule(lr){2-4} \cmidrule(lr){5-7} \cmidrule(lr){8-10}
    Condition                 & BAM & CFPRF & MRM & BAM & CFPRF & MRM & BAM & CFPRF & MRM \\
    \midrule
    Operational               & 0.83 & 0.64 & 0.74 & 0.53 & 0.38 & 0.47 & 0.22 & 0.27 & 0.21 \\
    localization-conditional  & 0.59 & 0.78 & 0.67 & 0.49 & 0.53 & 0.53 & 0.19 & 0.23 & 0.20 \\
    \bottomrule
  \end{tabular}
\end{table*}

\begin{figure*}[t]
  \centering
  \includegraphics[width=\linewidth]{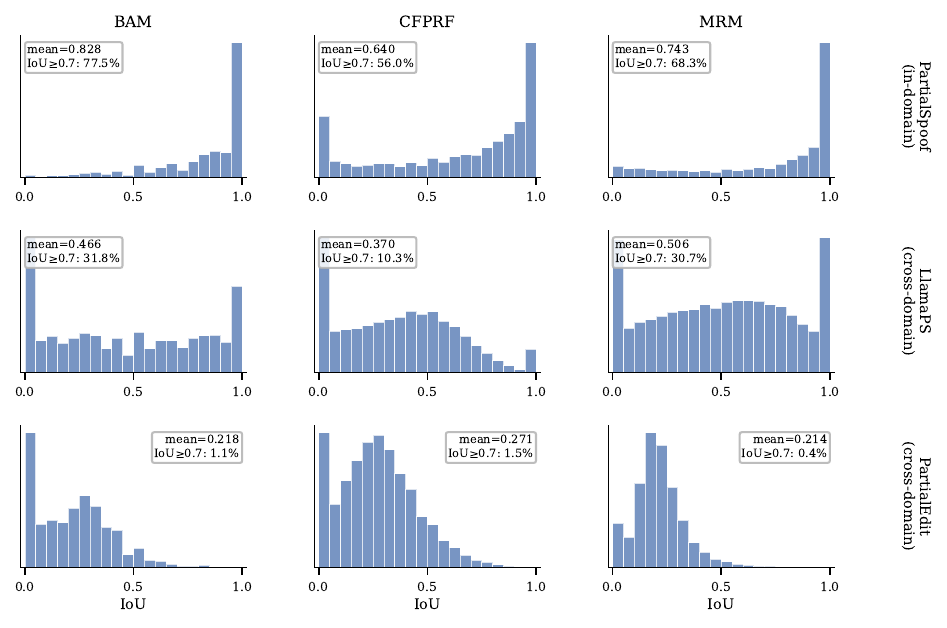}
  \caption{Per-utterance IoU distributions (operational condition: all utterances at the
           utt-EER threshold) Spike at IoU= 1.0 in the top two
rows: bonafide utterances correctly classified as bonafide (both prediction and ground-truth masks are empty; IoU= 1.0 by convention).
PartialEdit shows near-zero IoU across all detectors regardless of in-domain detection ability, confirming the detection localisation
dissociation described in Section~\ref{sec:results:localization}.
           }
  \label{fig:iou}
\end{figure*}

Detection and localization are related but dissociable.
Table~\ref{tab:iou} reports per-utterance mean IoU under both
conditions of Section~\ref{sec:protocol}.
On PartialSpoof, the localization-conditional ranking
(CFPRF best, MRM second, BAM third) inverts the operational
ranking, because CFPRF's higher false-alarm rate degrades its
operational denominator.
On LlamaPartialSpoof, all three detectors retain partial localization
ability, with localization-conditional IoU near 0.5.

PartialEdit shows a stronger dissociation. Although detectors still work, their predicted regions rarely align with the true edited word: fewer than 1.5~\% of utterances reach IoU~$\geq0.7$ (Figure~\ref{fig:iou}). Neural speech editing weakens the splice-boundary cues learned from PartialSpoof, so frame-level activation does not translate into accurate temporal localization. A scalar EER alone would hide this failure mode.

\section{Analysis}
\label{sec:analysis}

%

Section~\ref{sec:results} established that majority-vote fusion fails
cross-domain and that localization collapses on PartialEdit.
Two mechanisms account for these failures, and they are structurally
distinct.

\subsection{Score Distribution Collapse}
\label{sec:analysis:scores}

\begin{figure*}[t]
  \centering
  \includegraphics[width=\linewidth]{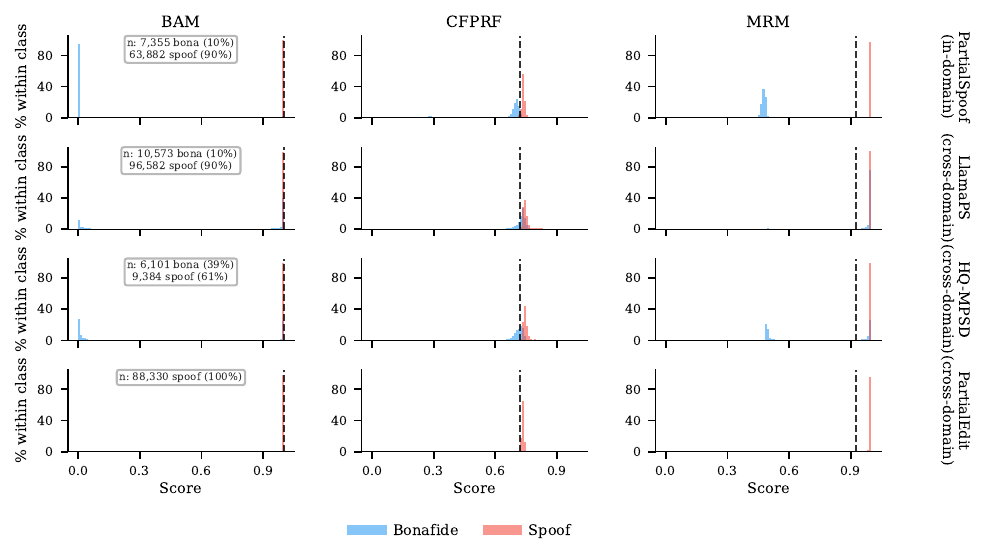}
  \caption{Detector score distributions for bonafide (blue) and spoof (red)
           utterances, each class normalized to 100\%. Rows: PartialSpoof
           (in-domain), LlamaPartialSpoof, HQ-MPSD, PartialEdit. Columns: BAM,
           CFPRF, MRM. The dashed line marks each detector's in-domain EER threshold,
           applied unchanged across datasets. Cross-domain, bona fide scores
           rise toward the spoof region while spoof scores stay high, so the
           fixed threshold rejects many genuine utterances (Table~\ref{tab:far}).}
  \label{fig:scores}
\end{figure*}

Figure~\ref{fig:scores} shows the mechanism at the score level.
In-domain, bona fide and spoof score distributions are well separated
for all three detectors; the EER threshold sits in a low-density
region between them.
On LlamaPartialSpoof and HQ-MPSD, the bona fide and spoof score
distributions overlap: bona fide scores rise toward the spoof region
while spoof scores stay high.
At the fixed threshold this rejects a large fraction of genuine
utterances (Table~\ref{tab:far}).
The threshold has not changed; the genuine audio has moved.
On PartialEdit, the distributions overlap near the center of the score
range: the frame scores retain partial detection signal, consistent with
the near-chance Seg-EER reported in Section~\ref{sec:results:crossdomain},
but, the overlap leaves no threshold that cleanly separates manipulated
from genuine frames.

These corpora fail in structurally different ways: LlamaPS and HQ-MPSD
shift the bona fide scores up into the spoof region (genuine audio is
rejected), whereas PartialEdit compresses the score range (partial
detection, but not sharp enough to localize).
Scalar Utt-EER describes the outcome but not the mechanism; the score and
IoU distributions expose it.

A natural objection to the fixed-threshold protocol
(Section~\ref{sec:protocol}) is that this degradation reflects a stale
threshold rather than a failure of the detector itself.
It does not.
Equal error rate is obtained by sweeping the decision threshold to the
point where false-accept and false-reject rates coincide, so the
cross-domain Utt-EER of Table~\ref{tab:detection} already corresponds to
the best equal-error operating point on each target domain, equivalent to
recalibrating the threshold with oracle access to target-domain labels.
The more than 20-fold EER increase on LlamaPartialSpoof
(Section~\ref{sec:results:crossdomain}) is measured at this recalibrated
point, and no choice of threshold can remove it.
The fixed-threshold ensemble BPCER (Section~\ref{sec:results:ensemble})
therefore separates into a recalibration-recoverable component and an
irreducible representational component, and threshold re-tuning addresses
only the former: even with the oracle recalibration of the ensemble thresholds
on target data, BPCER falls to 17.7\% only by trading it for an APCER of
9.7\%, so ACER settles at 13.7\%, far above the in-domain 0.6\%.
Recovering the remainder requires adapting the representation itself, for
example, the target-domain fine-tuning of Luong
\etal~\cite{luong2025robust}, at the cost of labeled target data.

\subsection{Correlated Failures Defeat Fusion}
\label{sec:analysis:correlation}

The premise of majority voting is that errors are
{complementary}: when one detector fails on an utterance,
the others succeed, and the vote corrects the mistake.
This premise holds in-domain.
On PartialSpoof, pairwise Jaccard error overlap between any two
detectors is low: 5.2\% (BAM/CFPRF), 17.5\% (BAM/MRM), and
8.2\% (CFPRF/MRM).
A wrong prediction from one detector is usually right from the
others, which is exactly why fusion reaches
\bpcer~$= 0.4\%$.

\begin{figure}[t]
  \centering
  \includegraphics[width=\linewidth]{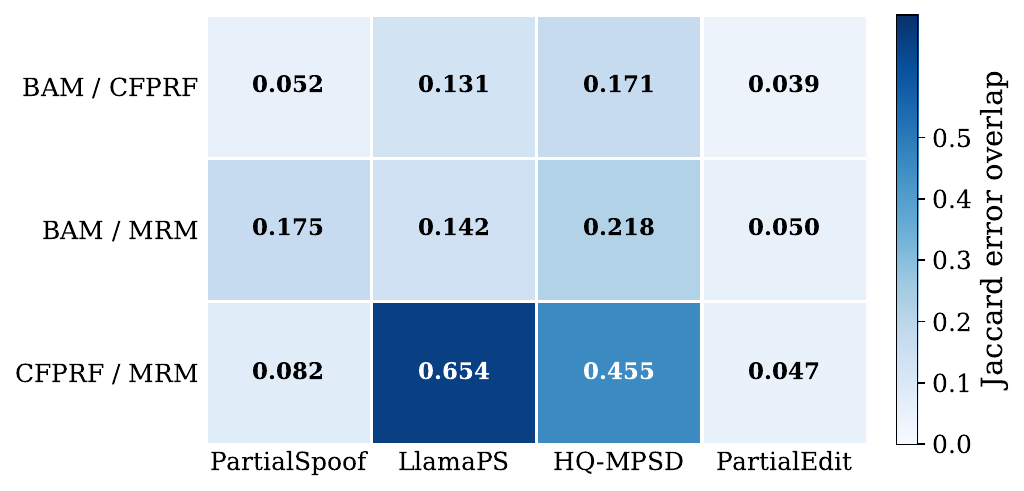}
  \caption{Pairwise Jaccard error overlap between detectors across datasets. Each cell gives the percentage of shared errors within the union of wrong predictions. In-domain overlaps stay below 18~\%, enabling majority voting to exploit complementary failures. Under cross-domain TTS shift, CFPRF/MRM overlap rises to 65.5\% on LlamaPS and 45.5\% on HQ-MPSD, suggesting that the failures are driven by shared training-domain bias rather than model architecture alone.}
  \label{fig:correlation}
\end{figure}

Under domain shift the premise breaks.
On LlamaPartialSpoof, CFPRF and MRM share 65.5\% of their errors
(Jaccard overlap, Figure~\ref{fig:correlation}), and when MRM fails on
an utterance CFPRF fails on the same one 72.7\% of the time.
BAM remains more independent (Jaccard 13.1--14.2\% with either
partner), but a two-to-one majority vote against BAM is enough to
produce the wrong decision on most of the CFPRF and MRM's shared failures.

These correlated failures are not caused by a shared SSL front-end: the
three detectors use distinct front-ends (Table~\ref{tab:models}) with
different pre-training objectives and corpora.
The correlation points instead to a shared training distribution.
All three detectors were trained on PartialSpoof, where synthesis
artifacts are generated by legacy TTS and voice-conversion systems.
LlamaPartialSpoof uses LLM-driven TTS insertion with forced alignment
post-processing, producing speech that is acoustically continuous
across the splice.
All three detectors, regardless of front-end, appear to rely on acoustic
cues specific to the PartialSpoof training distribution; when those cues
are absent, as in the cross-domain corpora, all three misjudge the same
utterances.
HQ-MPSD provides an independent replication: on a second cross-domain
TTS corpus with no shared synthesis systems, CFPRF and MRM again share a
large fraction of their errors (45.5\%, Figure~\ref{fig:correlation}).
On both cross-domain corpora this overlap is several times the in-domain
CFPRF/MRM value of 8.2\%.
This pattern is consistent with the finding of M\"{u}ller
\etal~\cite{muller2024harder} that performance gaps between spoofing
datasets are driven primarily by distributional shift rather than attack
difficulty.

\section{Conclusion}
\label{sec:conclusion}

%

This study asked whether partial spoof detectors are trustworthy under
operational conditions.
The answer is no, not because the detectors are poorly designed,
but because the conditions under which they were trained do not
reflect the conditions under which they are deployed.

The two failure modes of Section~\ref{sec:analysis} are consistent with a
common origin.
Their correlated errors cannot stem from a shared front-end, since the three
detectors use distinct ones; the factor they still share is training
exclusively on PartialSpoof legacy-TTS artifacts. This bears directly on benchmark practice.
In-domain EER measures generalization within a controlled distribution, not
trustworthiness on unseen audio.
Following ISO/IEC~30107-3~\cite{iso30107_3}, we argue that evaluation should
report biometric error rates on test sets qualitatively distinct from the
training distribution, not held-out samples from the same one.

Future work should pursue three directions.
First, training front-ends on phonetically natural neural TTS alongside
legacy artifacts to close the gap exposed by LlamaPartialSpoof; this also
tests our account, since detectors trained on neural-TTS edits should then
fail more independently.
Second, target-domain adaptation: Luong \etal~\cite{luong2025robust} show
that modest fine-tuning substantially reduces cross-domain EER.
Third, standardizing the localization metric: we recommend the per-utterance
\iou\ distribution~\cite{zhang2022iou}, which exposes the
detection--localization dissociation directly.


\section*{Code and Data}
{\raggedright\Urlmuskip=0mu
All analysis scripts and the underlying detector score outputs are
available at
\href{https://github.com/AVHBAC/partial-spoof-cross-domain-audit-reproducibility}{\nolinkurl{github.com/AVHBAC/partial-spoof-cross-domain-audit-reproducibility}};
the three audited detectors are open-source (Section~\ref{sec:models}).\par}

\section*{Acknowledgements}
This material is based upon work supported by the Center for Identification Technology Research and the National Science Foundation under Grant No.\ Clarkson 1650503 and 2413228.

{\small
\bibliographystyle{ieee}
\bibliography{references}
}

\end{document}